%% file: neurips_2026.tex
\pdfoutput=1
\documentclass{article}

\PassOptionsToPackage{numbers, sort}{natbib}
\PassOptionsToPackage{table}{xcolor}

\usepackage[preprint]{neurips_2026}

\usepackage[utf8]{inputenc}
\usepackage[T1]{fontenc}
\usepackage{url}
\usepackage{booktabs}
\usepackage{amsmath}
\usepackage{amssymb}
\usepackage{amsfonts}
\usepackage{bm}
\usepackage{nicefrac}
\usepackage{microtype}
\usepackage[table]{xcolor}
\definecolor{refblue}{rgb}{0.21,0.49,0.74}
\definecolor{bandgray}{gray}{0.92}   %
\usepackage[pagebackref,breaklinks,colorlinks,allcolors=refblue]{hyperref}

\usepackage{graphicx}
\usepackage{xspace}
\usepackage{multirow}
\usepackage{nicematrix}   %
\ExplSyntaxOn
\bool_if_exist:NT \l__nicematrix_color_inside_bool
  { \bool_set_true:N \l__nicematrix_color_inside_bool }
\ExplSyntaxOff

\makeatletter\def\input@path{{./}{../}}\makeatother
\graphicspath{{images/}{../}}

\usepackage[capitalize,noabbrev]{cleveref}

\input{math_commands.tex}

\input{macros_paper.tex}

\title{Faithful Observation-Grounded 3D Mesh Generation via Latent Forcing}

\author{%
\makebox[0pt][c]{%
Jonghoon Lee\textsuperscript{1}\enspace
Seong Hyeon Park\textsuperscript{2}\enspace
Byungwoo Jeon\textsuperscript{1}\enspace
Doosan Baek\textsuperscript{3}\enspace
Jinil Kim\textsuperscript{3}\enspace
Jinwoo Shin\textsuperscript{1,3,\dag}}\\[4pt]
\normalfont\textsuperscript{1}KAIST\quad \textsuperscript{2}Ajou University\quad \textsuperscript{3}Physics Sim Lab\\[3pt]
\normalfont\texttt{\{alphabet1, jinwoos\}@kaist.ac.kr}\quad \texttt{seonghyp@ajou.ac.kr}%
}

\begin{document}

\maketitle
\begingroup
\renewcommand{\thefootnote}{$\dagger$}
\footnotetext{Corresponding author.}
\endgroup

\input{sections/0_abstract}

\input{sections/1_introduction}

\input{sections/2_related_works}

\input{sections/3_method}

\input{sections/4_benchmark}

\input{sections/5_experiments}

\input{sections/6_conclusion}

\section*{Acknowledgements}
This research was supported by the ``Advanced GPU Utilization Support Program'' funded by the
Government of the Republic of Korea (Ministry of Science and ICT).

{\small
\bibliography{ref}
\bibliographystyle{unsrtnat}
}

\clearpage
\appendix
\crefalias{section}{appendix}

\input{sections/8_appendix}

\end{document}

%% file: math_commands.tex
\usepackage{amsmath,amsfonts,bm}

\def\eqref#1{equation~\ref{#1}}

\def\1{\bm{1}}

\DeclareMathAlphabet{\mathsfit}{\encodingdefault}{\sfdefault}{m}{sl}
\SetMathAlphabet{\mathsfit}{bold}{\encodingdefault}{\sfdefault}{bx}{n}

%% file: macros_paper.tex
\newcommand{\ours}{FORGE3D\xspace}          %
\newcommand{\Ours}{\textbf{FORGE3D}\xspace} %

\newcommand{\sam}{SAM\,3D Objects\xspace}

\newcommand{\trellis}{TRELLIS\xspace}
\newcommand{\slat}{SLAT\xspace}              %
\newcommand{\coords}{\mathbf{p}}             %
\newcommand{\actives}{\mathcal{P}}           %
\newcommand{\vis}{\mathcal{M}}               %
\newcommand{\invis}{\bar{\mathcal{M}}}       %
\newcommand{\xzero}{\mathbf{x}_0}            %
\newcommand{\xone}{\mathbf{x}_1}             %
\newcommand{\xt}{\mathbf{x}_t}               %
\newcommand{\vfield}{\mathbf{v}}             %
\newcommand{\Enc}{\mathcal{E}}               %
\newcommand{\Encss}{\mathcal{E}_{\mathrm{SS}}} %

\newcommand{\cdl}{CD-L1}
\newcommand{\fscore}[1]{F@#1}
\newcommand{\mdown}{$\downarrow$}
\newcommand{\mup}{$\uparrow$}

\colorlet{bestcolor}{green!10}     %
\colorlet{secondcolor}{green!4}    %
\newcommand{\bestcell}[1]{\cellcolor{bestcolor}\textbf{#1}}
\newcommand{\secondcell}[1]{\cellcolor{secondcolor}#1}
\newcommand{\bestbox}[1]{{\setlength{\fboxsep}{1pt}\smash{\colorbox{bestcolor}{\vphantom{Ag}\textbf{#1}}}}}
\newcommand{\secondbox}[1]{{\setlength{\fboxsep}{1pt}\smash{\colorbox{secondcolor}{\vphantom{Ag}#1}}}}

\defcitealias{chang2025reconviagen}{ReconViaGen}
\defcitealias{li2026pixal3d}{Pixal3D}
\defcitealias{wu2025amodal3r}{Amodal3R}
\defcitealias{zhao2025hunyuan3d2}{Hunyuan3D-2mv}
\defcitealias{cupid2025}{CUPID}
\defcitealias{sam3d2025objects}{SAM\,3D Objects}
\defcitealias{wang2025vggt}{VGGT}
\makeatletter
\newcommand{\methodcite}[1]{\nocite{#1}\hyperlink{cite.#1}{\@nameuse{al@#1}}}
\makeatother

\definecolor{revcolor}{rgb}{0,0,0}
\newenvironment{newtext}{\color{revcolor}}{}

%% file: sections/0_abstract.tex
\begin{abstract}
Recent 3D mesh generators produce visually compelling assets, yet faithfully reconstructing specific objects from real-world observations remains challenging. A practical mesh generation framework must jointly preserve observed 3D geometry and pixel-aligned appearance from one or more views while plausibly completing unseen regions. However, these observations often serve only as coarse conditioning signals, allowing generated geometry and appearance to deviate from the input. Moreover, existing 3D mesh benchmarks provide limited coverage of realistic scenes and challenging observation conditions needed to assess reconstruction faithfulness in real-world scenarios. To address these gaps, we introduce FORGE3D (Faithful Observation-Grounded 3D Mesh Generation), an observation-faithful mesh generation pipeline, and FORGE3DBench, a benchmark for evaluating observation faithfulness under realistic multi-view conditions. FORGE3D directly encodes geometric and visual observations into the generative latent space through geometry and appearance latent forcing, initializing generation from observed evidence. Applied to a pretrained generator, latent forcing already improves geometric fidelity without additional training, and finetuning with correspondence-aware multi-view attention further improves appearance. FORGE3DBench features more than 300 unique assets across 20 simulated backgrounds with 24 camera viewpoints, encompassing varied object placements, lighting conditions, and occlusions. Across three benchmarks, FORGE3D achieves state-of-the-art multi-view reconstruction performance in both geometry and appearance and improves downstream 6D pose estimation.
\end{abstract}

%% file: sections/1_introduction.tex
\section{Introduction}
\label{sec:intro}
Reconstructing 3D meshes from visual observations is a fundamental task in computer vision, supporting applications in robotics, augmented reality, simulation, and digital content creation. Recent advances in 3D generative models have enabled the creation of detailed, visually compelling meshes from images \citep{xiang2024trellis,sam3d2025objects,zhao2025hunyuan3d2}. By learning strong priors over geometry and appearance, these models can synthesize complete objects even from partial observations, making them promising tools for reconstructing objects encountered in real-world environments. Practical applications, however, require the generated mesh to match the observed parts of the particular object, and deviation of its shape or texture from the observations limits its usefulness in downstream tasks. Extending mesh generation to such applications therefore requires preserving observed geometry and appearance while plausibly completing unseen regions.

Real-world observations provide complementary evidence for faithful 3D generation. Depth measurements from
sources such as stereo cameras provide 3D points that should be preserved during generation, while
image pixels decide the appearance of the mesh. Additional views reveal previously occluded
surfaces and help resolve ambiguities. Existing generators exploit this evidence through image
conditioning \citep{sam3d2025objects,xiang2024trellis}, features from 3D reconstruction models
\citep{chang2025reconviagen}, and multi-view conditioning
\citep{li2026pixal3d,wu2025amodal3r,zhao2025hunyuan3d2}. Nevertheless, observations supplied as
conditioning signals can still be overridden by the generative prior, producing plausible meshes
whose local structures or textures deviate from the input. Jointly preserving observed 3D geometry
and pixel-aligned appearance thus remains a central challenge.

\input{figures/fig_overview}

Assessing this faithfulness also requires evaluation under the conditions in which objects are
encountered in practice. Isolated object renderings offer limited coverage of contextual clutter,
natural object placements, varying illumination, and occlusions caused by hands \citep{hampali2020honnotate,chao2021dexycb} or robot grippers. These conditions determine which surfaces are visible
and how reliably their geometry and appearance can be recovered. Evaluation under such conditions is
therefore necessary to establish whether a generator preserves available evidence while plausibly
completing unobserved regions. Advancing practical mesh generation requires addressing both how
observations guide generation and how faithfully the resulting meshes reflect those observations in
realistic settings.

To address these connected challenges, we introduce \textbf{FORGE3D}, an observation-faithful mesh
generation framework, and \textbf{FORGE3DBench}, a benchmark for evaluating this capability under
realistic multi-view conditions. FORGE3D explicitly initializes generation from observed geometric
and visual evidence. FORGE3DBench varies the scenes and observation conditions that determine the
evidence available to a generator, enabling evaluation of its ability to reconstruct observed
surfaces and complete missing regions.

FORGE3D is based on \textbf{geometry and appearance latent forcing} (\cref{fig:pipeline}). Our central insight is that
observations can directly populate the native latent spaces of a pretrained 3D generator
\citep{xiang2024trellis,sam3d2025objects}, allowing generation to begin from evidence already
available in the input. Geometry latent forcing encodes aggregated 3D observations into the source
latent of the geometry-generation stage. Appearance latent forcing uses voxel-to-image
correspondences to aggregate DINOv2 image features \citep{oquab2024dinov2} across the views that
observe each voxel and encode them into the structured latent used for mesh generation. Observed locations receive these
appearance-derived latents, while unobserved locations receive noise to support completion. This
construction grounds both stages in the input observations while retaining the generative prior's
ability to synthesize unseen surfaces.

\input{figures/fig_pipeline.tex}

Applied to the frozen pretrained generator, latent forcing already improves geoMETRIC fidelity
without additional training. We further fine-tune both the sparse-structure and structured-latent
flows \citep{lipman2023flowmatching} to generate complete meshes from partially observed latent
sources, which also improves appearance. Correspondence-aware multi-view
attention complements this initialization by directing voxel queries toward relevant image patches
across views while retaining global context from an anchor view. The resulting framework uses
aggregated observations to establish the generation source and individual image views to guide its
subsequent evolution, improving faithfulness in both geometry and appearance.

FORGE3DBench comprises more than 300 unique assets across 20 realistic simulated scenes with 24
camera viewpoints. It encompasses diverse object placements, lighting conditions, and occlusion
patterns, including objects grasped by hands or robot grippers. These variations expose a generator
to evidence that is incomplete, occluded, or distributed across viewpoints. The benchmark therefore extends evaluation beyond isolated object
reconstruction to the observation conditions that practical mesh generation must accommodate.

Our contributions comprise FORGE3D, which directly incorporates observed geometry and appearance
into the generative source through latent forcing, and FORGE3DBench, which evaluates observation
faithfulness under diverse and realistic observation conditions. Across three benchmarks, FORGE3D
achieves state-of-the-art multi-view reconstruction performance in both geometry and appearance.
Our experiments show that latent forcing improves geometric fidelity even without additional
training, that fine-tuning with correspondence-aware multi-view attention further improves
appearance, and that the reconstructed meshes improve downstream 6D pose estimation
\citep{lee2025any6d,wen2024foundationpose}.

%% file: figures/fig_overview.tex
\begin{figure*}[t]
  \centering
\includegraphics[width=1\linewidth]{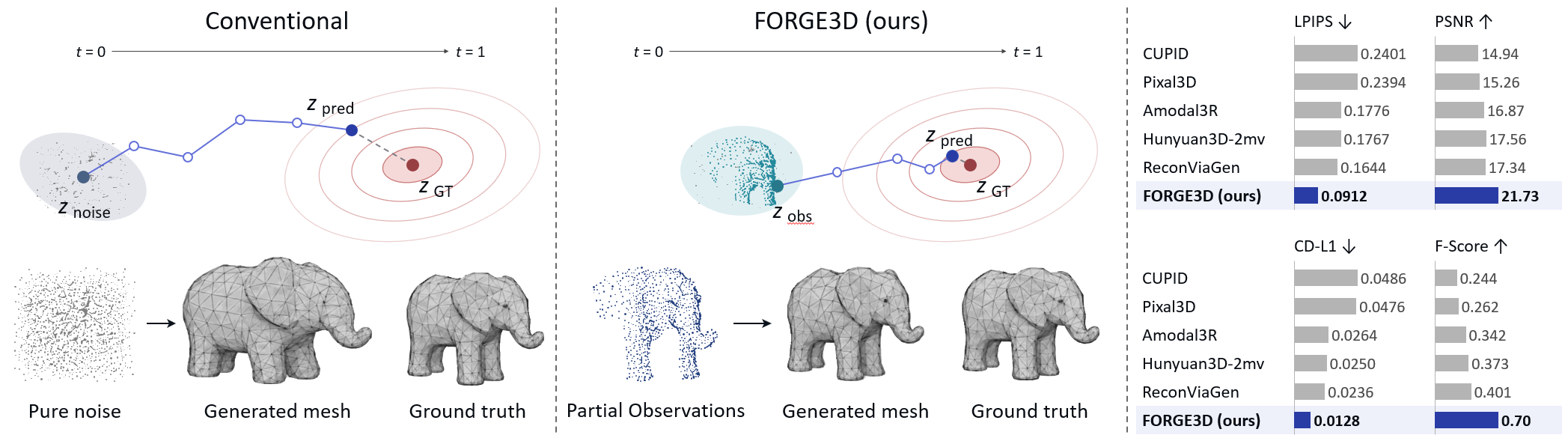}
\caption{\textbf{Overview of \ours{}.}
Conventional 3D generators initialize their generative flows from pure Gaussian noise (left).
\ours{} instead encodes observed 3D points and image features with the generator's own VAE encoders, producing latents in the spaces where the geometry and appearance flows operate (middle).
Starting from this initialization, the flows preserve observed geometry and appearance while completing unobserved regions.
\ours{} achieves higher geometric accuracy and appearance fidelity than existing methods (right).}

  \label{fig:overview}
\end{figure*}

%% file: figures/fig_pipeline.tex
\begin{figure*}[t]
  \centering
\includegraphics[width=0.93\linewidth]{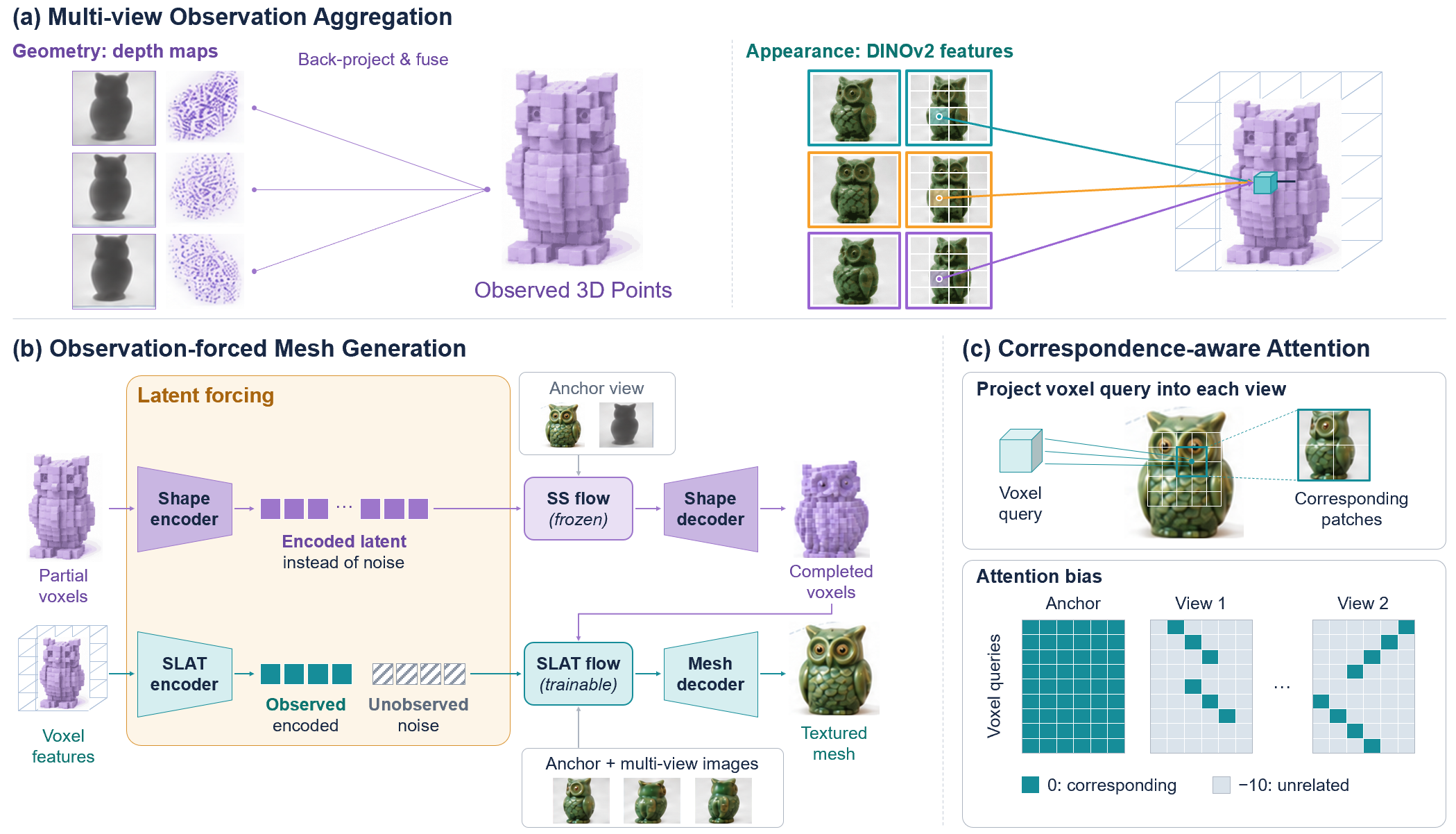}
  \caption{\textbf{\ours Pipeline.} \textbf{(a)} We back-project per-view depth into 3D, fuse the visible points in a shared canonical space, and use correspondences between voxels and image patches to aggregate multi-view image features at the observed voxels. \textbf{(b)} \textbf{Geometry forcing} initializes the sparse-structure flow with the encoded partial voxels, and the flow completes the unobserved geometry. \textbf{Appearance forcing} initializes the \slat{} flow with the encoded image features at observed voxels and with noise at unobserved voxels; the flow then completes the latent, which is decoded into a textured mesh. \textbf{(c)} Correspondence-aware multi-view attention biases each voxel query toward the image patches it projects to, helping preserve observed details while completing unseen regions.}
  \label{fig:pipeline}
\end{figure*}

%% file: sections/2_related_works.tex
\section{Related Work}%
\label{sec:related}

\paragraph{Multi-view 3D reconstruction and generation.}
Multi-view 3D reconstruction is a longstanding problem in computer vision. Recent methods such as DUSt3R~\citep{wang2024dust3r}, MASt3R~\citep{leroy2024mast3r}, and VGGT~\citep{wang2025vggt} recover scene geometry and cross-view correspondences from multiple images, but are not designed to generate complete textured meshes beyond observed surfaces. In parallel, image-to-3D generators such as \trellis~\citep{xiang2024trellis} and \sam~\citep{sam3d2025objects} leverage learned priors to produce complete objects from a single image. Extending these generators to faithfully integrate multiple observations remains nontrivial. Recent approaches incorporate multi-view reconstruction priors~\citep{chang2025reconviagen}, condition on partial point-cloud geometry~\citep{hu2026axolotl3d,recgen}, or inject spatially aligned image features into generation~\citep{li2026pixal3d,cupid2025}. Despite this progress, preserving both observed depth and image appearance remains challenging. \ours{} introduces a simple multi-view conditioning scheme that directly initializes geometry and appearance flows with encoded observations in the generator's native latent spaces.

\paragraph{6D object pose estimation.}
Many existing 6D pose estimation methods rely on a known CAD model to recover an object's rotation and translation through alignment given image and depth observations~\citep{labbe2022megapose,wen2024foundationpose}. However, since CAD models are not always available in real-world applications, model-free approaches instead estimate poses from reference and query view observations without a supplied CAD model. Any6D~\citep{lee2025any6d}, reconstructs a mesh using an image-to-3D generator and adapts the pose refinement and selection modules of FoundationPose~\citep{wen2024foundationpose} to estimate object size and pose from RGB-D observations. In multi-view settings, AlignPose~\citep{alignpose} registers features from rendered images onto the mesh surface and refines poses by aligning their projections with observed image features across views. These approaches highlight the importance of both appearance and geometric fidelity: image-aligned appearance supports reliable feature matching, while accurate surface geometry supports feature projection and depth-based refinement. When generated meshes are used instead of CAD models, discrepancies in either property can compromise pose estimation. \ours{} addresses this need by generating meshes that faithfully reflect multi-view image and depth observations, providing accurate object representations for downstream pose estimation.

\paragraph{Benchmarks for 3D reconstruction and generation.}
Evaluating 3D reconstruction and generation requires benchmarks spanning diverse object shapes, backgrounds, and observation conditions. Toys4K~\citep{stojanov2021toys4k} provides diverse synthetic object assets for rendered-image evaluation, while OmniObject3D~\citep{wu2023omniobject3d} offers real-scanned objects with object-centric captures and renderings. Moving toward scene-level settings, RecGen~\citep{recgen} constructs large-scale synthetic RGB-D training data with synthetic multi-object scenes, while InstaScene~\citep{instascene} evaluates object completion in realistic indoor environments from a pool of 92 object assets. Extending on these efforts, FORGE3DBench (\cref{sec:benchmark}) evaluates multi-view mesh generation using more than 300 assets across diverse indoor and outdoor scenes. It combines realistic backgrounds, varied lighting, and both unobstructed and occluded observations to assess geometric and appearance fidelity.

%% file: sections/3_method.tex
\section{Method}
\label{sec:method}

\subsection{Preliminaries: 3D Generation and Latent Representations}
\label{sec:method:prelim}

We build on \sam{}~\citep{sam3d2025objects}, a two-stage image-conditioned 3D generator. Its first stage generates a sparse voxel structure describing the object's coarse geometry, and its second stage generates structured latents (\slat{}) on these voxels, which are decoded into a mesh with detailed geometry and appearance. Both stages operate in latent spaces defined by pretrained encoders, providing a direct interface for encoding observed evidence.

The sparse-structure encoder maps a voxel occupancy grid into a geometry latent. Consequently, geometric observations from multiple views can be encoded by transforming their observed 3D points into a shared coordinate frame, voxelizing the combined points, and applying the same encoder. This produces a latent representation of the observed surface, even when the observations cover only part of the object.

The \slat{} representation~\citep{xiang2024trellis} is constructed from multi-view visual features. To encode a complete 3D asset, DINOv2~\citep{oquab2024dinov2} feature maps are extracted from images rendered around it. Each active voxel is projected into these images to retrieve features from the corresponding patches. When features from multiple views correspond to the same voxel, they are averaged to obtain a single voxel-aligned feature. The \slat{} encoder processes these features as spatially indexed tokens and maps them into local latents representing fine geometry and appearance.

This construction naturally allows us to encode partial observations by applying the same procedure to the available views. Depth measurements or geometry estimated by an external model such as VGGT establish correspondences between observed 3D locations and image patches. Because appearance is represented by patch features, this aggregation does not require exact pixel-to-pixel matching across images, although accurate geometric correspondence remains beneficial. The existing encoders therefore allow us to express multi-view geometry and appearance directly in the generator's latent spaces without introducing a separate learned representation for combining these modalities.

\subsection{Latent Forcing from Multi-view Observations}
\label{sec:method:aggregation}

We use encoded multi-view observations to initialize the two generative flows. For geometry, we aggregate the observed 3D points in a shared canonical frame and voxelize them into a partial occupancy grid $O$. Applying the pretrained sparse-structure encoder gives
\begin{equation}
\mathbf{z}_{\mathrm{SS}}^{\mathrm{obs}}=\Encss(O).
\label{eq:geometry_seed}
\end{equation}
We replace the sparse-structure flow's initial noise with this latent. The flow then completes the partial geometric representation, producing the active-voxel set $\actives$ on which mesh generation proceeds.

For appearance, we determine which active voxels are visible in each input view using depth consistency or ray-marching through the voxel structure. Let $\vis$ denote the voxels visible in at least one view and $\invis=\actives\setminus\vis$ the unobserved voxels. For each observed voxel $\coords$, we retrieve the corresponding DINOv2 features from the views that see it. When features from multiple views correspond to the same voxel, we average them to obtain a single voxel-aligned feature $\mathbf{f}^{(\coords)}$. We construct the encoder input by assigning these features to observed voxels and Gaussian noise to unobserved voxels:
\begin{equation}
\widetilde{\mathbf{f}}^{(\coords)}=
\begin{cases}
\mathbf{f}^{(\coords)}, & \coords\in\vis,\\[2pt]
\boldsymbol{\epsilon}^{(\coords)},\quad \boldsymbol{\epsilon}^{(\coords)}\sim\mathcal{N}(0,I), & \coords\in\invis.
\end{cases}
\label{eq:seed}
\end{equation}
We then pass the entire voxel-aligned feature tensor through the pretrained \slat{} encoder:
\begin{equation}
\mathbf{z}_{\mathrm{SLAT}}=\Enc\!\left(\{(\coords,\widetilde{\mathbf{f}}^{(\coords)})\}_{\coords\in\actives}\right).
\label{eq:appearance_seed}
\end{equation}
The \slat{} flow starts from $\xzero=\mathbf{z}_{\mathrm{SLAT}}$ and generates a complete latent representation, which is decoded into a textured mesh.

We call this initialization procedure \textbf{latent forcing}. Observations are encoded directly into the generative state, giving generation a starting point grounded in the particular object being reconstructed. The latent evolves freely after initialization, without repeated overwriting. As shown in Table~\ref{tab:ablation}, latent forcing already improves geometric fidelity when applied to the frozen pretrained backbone, demonstrating its effectiveness without additional training. We subsequently fine-tune both flows to better exploit these partially observed initializations, as described in Section~\ref{sec:method:train}.

\subsection{Training with Multi-view Correspondence Attention}
\label{sec:method:model}
\label{sec:method:train}

We propose a lightweight fine-tuning strategy that adapts both generation stages to transform partially observed latent initializations into complete-object latents. Unlike approaches that introduce external encoders or modalities absent from pretraining, we reuse the backbone's pretrained encoders, latent representations, and conditioning pathways. This reduces the need to learn new cross-modal alignments and is designed to retain the backbone's pretrained knowledge. We optimize both stages with a flow-matching objective, encouraging the model to learn to preserve the encoded evidence while completing missing geometry and appearance:
\begin{equation}
\xt=(1-t)\xzero+t\xone,\qquad
\mathcal{L}_{\mathrm{flow}}
=
\mathbb{E}_{t,\xzero,\xone}
\left[
\left\|
\vfield_\theta(\xt,t,c)-(\xone-\xzero)
\right\|_2^2
\right],
\label{eq:flow}
\end{equation}
where $t\sim\mathcal{U}(0,1)$, $\xzero$ is the initialization constructed by latent forcing, $\xone$ is the complete-object target latent, and $c$ denotes the conditioning inputs.

\paragraph{Sparse-structure flow.}
We retain the original anchor-view conditions shown in Figure~\ref{fig:pipeline} without introducing additional conditioning branches. Since multi-view geometry is already aggregated into the initial latent, we train this flow to map the encoded partial occupancy to the complete occupancy latent. This incorporates multi-view geometric evidence while preserving the backbone's conditioning architecture.

\paragraph{SLAT flow.}
We use the same objective to predict the complete-object \slat{} from the encoded feature-and-noise initialization $\mathbf{z}_{\mathrm{SLAT}}$, supervising all active voxels. We retain the full anchor-view conditioning and supplement it with DINOv2 patch features from object-centric crops of auxiliary views, using the shared pretrained image projection. These features provide additional evidence about the target's appearance and fine geometry without replicating the full conditioning pathway for every view. We add camera embeddings derived from anchor-relative Pl\"ucker rays~\citep{zhang2024raydiffusion,tang2024lgm} through a zero-initialized learned projection, then concatenate the auxiliary tokens with the anchor tokens.

\paragraph{Multi-view correspondence attention.}
To connect each voxel query with relevant image evidence, we introduce a geometric bias in the \slat{} flow's cross-attention, as presented in \cref{fig:pipeline}. For auxiliary views, we assign zero bias to the projected patch and its Chebyshev-radius-one neighborhood, yielding a $3\times3$ window clipped to the patch-grid boundaries; all other patches receive a bias of $-10$. This soft bias encourages attention to geometrically corresponding features. The bias is computed once per sample and reused across transformer blocks and sampling steps. Further details of the attention design are provided in \cref{sec:app:impl}.

%% file: sections/4_benchmark.tex
\section{FORGE3DBench}
\label{sec:benchmark}

\input{figures/fig_psl_benchmark.tex}

Evaluating mesh generation for practical use requires diverse unseen objects, realistic object placements and occlusions, and varied scene backgrounds and illumination. Existing benchmarks often evaluate isolated objects against plain backgrounds~\citep{stojanov2021toys4k} or offer limited object diversity~\citep{chao2021dexycb}, leaving these conditions insufficiently explored. To address this gap, we introduce \textbf{FORGE3DBench} (\cref{fig:psl_benchmark}), a benchmark for observation-faithful 3D mesh generation comprising 120 multi-object scenes assembled from more than 300 unique assets.

FORGE3DBench places objects naturally within realistic environments, including parks and factories, with occlusions arising from surrounding objects and supporting surfaces. We also include robot grasping scenarios using Fourier Intelligence's GR-1~\citep{gr1}, where the robot hand grasps  the target object. 
These settings reflect practical applications that require reconstructing manipulated objects for downstream tasks such as grasp affordance prediction. We render the scenes in Unreal Engine~\citep{unrealengine}, using physically
based rendering to reproduce realistic materials and illumination. By varying lighting conditions and light-source positions, we capture changes in shadows, shading, and visibility encountered in real-world environments. Each scene is captured from 24 calibrated viewpoints at $1440\times1440$ resolution, with metric depth and per-instance modal and amodal masks. Together, these annotations support evaluation of geometric and appearance fidelity under varying visibility, illumination, and scene context. More examples are shown in \cref{sec:app:bench_montage}.

%% file: figures/fig_psl_benchmark.tex
\begin{figure}[t]
  \centering
  \includegraphics[width=\linewidth]{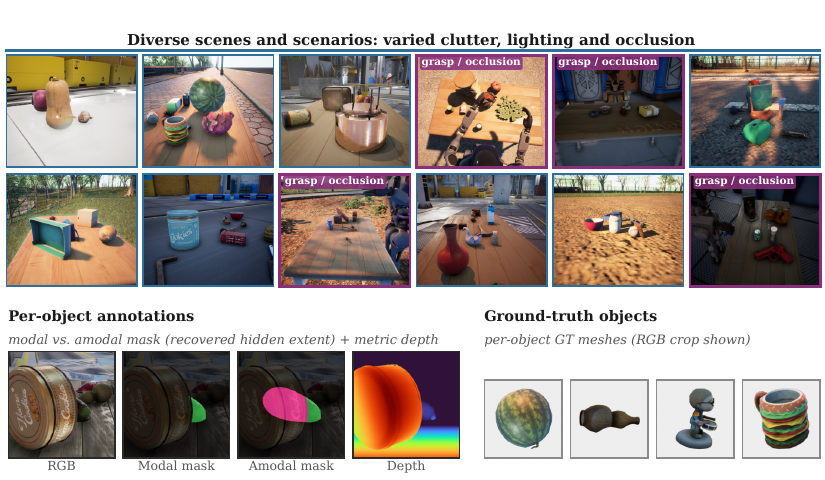}
  \caption{\textbf{FORGE3DBench overview.}
  \textbf{Gallery} (top): representative examples from FORGE3DBench, which comprises $20$ scenes
  with diverse object collections and lighting conditions. Each scene is captured from $24$
  calibrated viewpoints. Highlighted tiles show robot grasping scenarios with partial and heavy object
  occlusion.
  \textbf{Per-object annotations} (bottom left): for an occluded object, the modal mask (green)
  covers only the visible region, and the amodal mask (magenta) covers the full object extent,
  including the parts occluded in that view. The metric depth map is shown alongside.
  \textbf{Ground-truth objects} (bottom right): each object is paired with a GT mesh; the RGB
  crops shown are cut out with each object's instance mask.}
  \label{fig:psl_benchmark}
\end{figure}

%% file: sections/5_experiments.tex
\section{Experiments}
\label{sec:exp}

\subsection{Setup}
\label{sec:exp:setup}

\paragraph{Datasets.}
For training, we use the TRELLIS-500K dataset~\citep{xiang2024trellis} and the synthetic dataset of RecGen~\citep{recgen}, which provides rendered scenes with randomized object placements. Following the TRELLIS data filtering procedure, we exclude samples below an aesthetic quality threshold and remove assets containing multiple objects or entire scenes. For mesh generation evaluation, we use 300 randomly selected objects from Toys4K~\citep{stojanov2021toys4k}, a collection of diverse textured toy assets; 100 subsampled objects from OmniObject3D~\citep{wu2023omniobject3d}, a dataset of scanned real-world objects; and FORGE3DBench (\cref{sec:benchmark}), our benchmark featuring realistic scenes with varied object placements, lighting, and occlusions. We run 638 generation scenarios in our benchmark. We additionally evaluate downstream 6D pose estimation on HO3D-MV and DexYCB-MV, multi-view settings of HO-3D~\citep{hampali2020honnotate} and DexYCB~\citep{chao2021dexycb} in which each object is reconstructed from at most four RGB-D reference views.

\paragraph{Metrics.}
We evaluate geometric fidelity using Chamfer-L1 (CD-L1) and F-score at a threshold of $0.01$ (\fscore{0.01}) in unit-cube coordinates, and appearance quality using LPIPS, SSIM, and PSNR. Unless stated otherwise, each method receives four input views; we keep the front view fixed as an input and randomly sample the additional input viewpoints.For benchmarks with real-world captures or scene backgrounds~\citep{wu2023omniobject3d}, we use the captured images directly as model inputs rather than mesh renderings, and evaluate against additional captured views of the same object. For downstream 6D pose estimation, we report ADD, ADD-S, and BOP Average Recall (AR), which averages recall across the VSD, MSSD, and MSPD criteria.

\paragraph{Baselines.}
We compare against state-of-the-art textured mesh generation methods, including
ReconViaGen~\citep{chang2025reconviagen}, Amodal3R~\citep{wu2025amodal3r},
CUPID~\citep{cupid2025}, Hunyuan3D-2mv~\citep{zhao2025hunyuan3d2}, and
Pixal3D~\citep{li2026pixal3d}.
We exclude methods that generate only untextured geometry, as our evaluation
considers both geometric fidelity and appearance alignment with the input observations.
We use the official multi-view implementations of Hunyuan3D-2mv, which accepts up to four input
views, and Pixal3D, which additionally uses the ground-truth cameras.

\paragraph{Implementation details.}
We fine-tune both the sparse-structure and \slat{} flows using AdamW with a cosine learning-rate schedule, gradient-norm clipping at $1.0$, and an EMA decay of $0.999$. We train the sparse-structure flow for $50$k iterations with an effective batch size of $32$, and the \slat{} flow for $60$k iterations with an effective batch size of $12$. Training uses up to eight input views. To preserve the pretrained generative prior while supporting variable-view inputs, we omit latent forcing with probability $15\%$, use a single-view seed with probability $35\%$, and use seeds aggregated from a randomly selected number of views between two and eight with probability $50\%$. Training uses four NVIDIA A100 GPUs without gradient accumulation or gradient checkpointing and takes approximately four days in total.

\subsection{Results}
\label{sec:exp:main}

We evaluate the effectiveness of \ours{} through three research questions:

\noindent\textbf{Q1.} Does \ours{} reconstruct observed objects more faithfully than existing methods, and does latent forcing contribute to this fidelity?

\noindent\textbf{Q2.} Can \ours{} effectively exploit additional input views?

\noindent\textbf{Q3.} Do the reconstructed meshes improve downstream 6D pose estimation?

\input{tables/tab_main.tex}
\paragraph{Multi-view generation (Q1).}
\cref{tab:main} evaluates whether \ours{} faithfully reconstructs both the geometry and appearance of the observed objects. Across Toys4K, OmniObject3D, and FORGE3DBench, \ours{} achieves the best score in every column. These consistent gains, including under realistic backgrounds and partial occlusion, demonstrate our ability to generate faithful meshes despite variations in lighting, visibility, and scene context. This ability also extends to single-view generation, where \ours{} achieves the best score on every metric (\cref{tab:singleview} in the appendix). Qualitative comparisons on FORGE3DBench are provided in \cref{fig:qualitative} in the appendix.

\input{tables/tab_pose.tex}
\paragraph{6D pose estimation (Q3).}
\label{sec:exp:pose}
We evaluate whether the reconstructed meshes can reliably support downstream 6D pose estimation by using them as substitutes for ground-truth CAD models in an RGB-D pose estimation pipeline based on Any6D~\citep{lee2025any6d}. Given multi-view observations from a video and their corresponding object masks, we first reconstruct the target mesh. For each query RGB-D frame, the pipeline uses the rendered views of the mesh to estimate the object's relative transformation between the reference frame and the query frame. Since pose estimation uses both mesh geometry and rendered appearance, this task evaluates whether reconstruction fidelity translates into practical utility. On HO3D and DexYCB, \ours{} achieves the best out of the baselines across all metrics. These results demonstrate that the generated meshes can support downstream pose estimation without requiring ground-truth CAD models.

\subsection{Ablation and Analysis}
\label{sec:views_vggt}

\input{tables/tab_ablation}
\paragraph{Component analysis (Q1).}
To analyze the role of each component, we progressively apply latent forcing and fine-tune the two generation stages, as shown in \cref{tab:ablation}. Latent forcing improves geometric fidelity even when applied at test time to the frozen pretrained backbone, demonstrating its effectiveness without additional training. Fine-tuning the \slat{} flow substantially improves appearance while retaining most of the geometric gains. Further fine-tuning the sparse-structure flow improves every metric. These findings highlight the complementary roles of test-time latent forcing and adaptation of the two training stages.

\input{tables/tab_ablation_vggt}
\paragraph{View scaling (Q2).}
\cref{tab:viewscaling} examines whether additional input views translate into better 3D mesh generation. The largest gain comes from adding a second view, and keep improves as more views are provided. This suggests that the method can integrate complementary evidence as additional views reveal previously unseen surfaces.

\paragraph{Performance without ground-truth depth.}
To evaluate applicability to real-world settings where ground-truth depth may be unavailable, we replace the depth-derived seed with a point-map seed predicted by VGGT. \cref{tab:vggt} compares these two sources on OmniObject3D using four input views. With the predicted seed, appearance is largely preserved, while geometric fidelity decreases: \cdl{} rises from $0.0136$ to $0.0258$ and \fscore{0.01} drops from $0.723$ to $0.414$, showing that the accuracy of the geometric evidence mainly affects the reconstructed shape. Even without ground-truth depth, \ours{} retains better appearance metrics and F-score than all baselines in \cref{tab:main}, with a comparable \cdl{}.

%% file: tables/tab_main.tex
\begin{table}[t]
\centering
\caption{\textbf{Four-view mesh reconstruction results.}
Each method receives four input views. $\downarrow$/$\uparrow$ indicates lower/higher is better.
We denote \bestbox{best} and \secondbox{second best} values within each dataset.}
\label{tab:main}
\setlength{\tabcolsep}{2.2pt}
\begin{NiceTabular}{@{}lcccccc@{}}
\toprule
& \multicolumn{3}{c}{Appearance}
& \multicolumn{2}{c}{Geometry} \\
\cmidrule(lr){2-4}
\cmidrule(lr){5-6}
Method
& LPIPS $\downarrow$ & PSNR $\uparrow$ & SSIM $\uparrow$
& \cdl{} $\downarrow$ & \fscore{0.01} $\uparrow$ \\
\midrule
\rowcolor{bandgray}\Block[l]{1-6}{\textbf{Toys4K}\enspace\textit{(synthetic objects)}} & & & & & \\
\methodcite{chang2025reconviagen}
& 0.0884 & 20.70 & 0.915
& 0.0147 & 0.516 \\
\methodcite{li2026pixal3d}
& \secondcell{0.0651} & \secondcell{23.33} & \secondcell{0.932}
& \secondcell{0.0095} & \secondcell{0.749} \\
\methodcite{wu2025amodal3r}
& 0.1223 & 18.38 & 0.898
& 0.0221 & 0.407 \\
\methodcite{zhao2025hunyuan3d2}
& 0.0970 & 20.46 & 0.913
& 0.0165 & 0.514 \\
\methodcite{cupid2025}
& 0.1120 & 20.01 & 0.910
& 0.0227 & 0.481 \\
\Ours
& \bestcell{0.0553} & \bestcell{24.71} & \bestcell{0.939}
& \bestcell{0.0080} & \bestcell{0.845} \\
\midrule
\rowcolor{bandgray}\Block[l]{1-6}{\textbf{OmniObject3D}\enspace\textit{(real-scanned objects)}} & & & & & \\
\methodcite{chang2025reconviagen}
& 0.2038 & 16.80 & 0.847
& 0.0296 & \secondcell{0.369} \\
\methodcite{li2026pixal3d}
& \secondcell{0.1950} & \secondcell{16.87} & 0.857
& \secondcell{0.0259} & 0.358 \\
\methodcite{wu2025amodal3r}
& 0.2114 & 16.00 & 0.824
& 0.0302 & 0.294 \\
\methodcite{zhao2025hunyuan3d2}
& 0.2078 & 16.60 & \secondcell{0.858}
& 0.0271 & 0.339 \\
\methodcite{cupid2025}
& 0.2184 & 16.10 & 0.847
& 0.0384 & 0.320 \\
\Ours
& \bestcell{0.1628} & \bestcell{18.25} & \bestcell{0.873}
& \bestcell{0.0136} & \bestcell{0.723} \\
\midrule
\rowcolor{bandgray}\Block[l]{1-6}{\textbf{FORGE3DBench}\enspace\textit{(multi-object scenes with occlusion)}} & & & & & \\
\methodcite{chang2025reconviagen}
& \secondcell{0.1644} & 17.34 & 0.821
& \secondcell{0.0236} & \secondcell{0.401} \\
\methodcite{li2026pixal3d}
& 0.2394 & 15.26 & 0.806
& 0.0476 & 0.262 \\
\methodcite{wu2025amodal3r}
& 0.1776 & 16.87 & 0.806
& 0.0264 & 0.342 \\
\methodcite{zhao2025hunyuan3d2}
& 0.1767 & \secondcell{17.56} & \secondcell{0.835}
& 0.0250 & 0.373 \\
\methodcite{cupid2025}
& 0.2401 & 14.94 & 0.805
& 0.0486 & 0.244 \\
\Ours
& \bestcell{0.0912} & \bestcell{21.73} & \bestcell{0.888}
& \bestcell{0.0128} & \bestcell{0.701} \\
\bottomrule
\end{NiceTabular}
\end{table}

%% file: tables/tab_pose.tex
\begin{table}[t]
\centering
\caption{\textbf{Model-free 6D object pose estimation from generated meshes} (Any6D/FoundationPose protocol).
Every mesh is reconstructed from at most four RGB-D reference views of the same object.
We denote \bestbox{best} and \secondbox{second best} values in each column.}
\label{tab:pose}
\setlength{\tabcolsep}{6pt}
\begin{NiceTabular}{lcccccc}
\toprule
 & \multicolumn{3}{c}{HO3D} & \multicolumn{3}{c}{DexYCB} \\
\cmidrule(lr){2-4}\cmidrule(lr){5-7}
Method & ADD \mup & ADD-S \mup & AR \mup & ADD \mup & ADD-S \mup & AR \mup \\
\midrule
\methodcite{chang2025reconviagen} & \secondcell{47.0} & 97.0 & 53.2 & 69.0 & 88.0 & 69.5 \\
\methodcite{li2026pixal3d} & 44.0 & 98.0 & \secondcell{53.5} & \secondcell{76.0} & 82.0 & 74.7 \\
\methodcite{wu2025amodal3r} & 7.0 & 13.0 & 7.6 & 41.0 & 52.0 & 40.2 \\
\methodcite{zhao2025hunyuan3d2} & 33.0 & \secondcell{99.0} & 43.0 & \secondcell{76.0} & \secondcell{95.0} & \secondcell{76.5} \\
\methodcite{cupid2025} & 24.0 & 61.0 & 29.2 & 44.0 & 73.0 & 48.8 \\
\Ours & \bestcell{76.0} & \bestcell{100.0} & \bestcell{73.6} & \bestcell{78.0} & \bestcell{98.0} & \bestcell{76.7} \\
\bottomrule
\end{NiceTabular}
\end{table}

%% file: tables/tab_ablation.tex
\begin{table}[t]
\centering
\caption{\textbf{Ablation of latent forcing and fine-tuning.} We denote \bestbox{best} and \secondbox{second best} values in each column. Starting from the pretrained \sam{}~\citep{sam3d2025objects}, we cumulatively add training-free latent forcing, \slat{} flow fine-tuning, and sparse-structure (SS) flow fine-tuning. LPIPS, PSNR, and SSIM are averaged over input and novel views.}
\label{tab:ablation}
\setlength{\tabcolsep}{6pt}
\begin{NiceTabular}{lccccc}
\toprule
Setting & LPIPS \mdown & PSNR \mup & SSIM \mup & \cdl{} \mdown & \fscore{0.01} \mup \\
\midrule
Pretrained model & 0.1030 & 20.24 & 0.912 & 0.0159 & 0.524 \\
$+$ training-free forcing            & 0.0905 & 19.36 & 0.903 & 0.0097 & 0.762 \\
$+$ trained \slat{} flow             & \secondcell{0.0681} & \secondcell{23.00} & \secondcell{0.927} & \secondcell{0.0095} & \secondcell{0.771} \\
$+$ trained \slat{} $+$ SS flow      & \bestcell{0.0554} & \bestcell{24.72} & \bestcell{0.939} & \bestcell{0.0080} & \bestcell{0.845} \\
\bottomrule
\end{NiceTabular}
\end{table}

%% file: tables/tab_ablation_vggt.tex
\begin{table*}[t]
\centering

\begin{minipage}[t]{0.47\textwidth}
\centering
\caption{\textbf{View scaling.}
Results of \ours{} on Toys4K with different numbers of input views.}
\label{tab:viewscaling}

\vspace{2pt}
\setlength{\tabcolsep}{2pt}
\begin{NiceTabular}{@{}lccccc@{}}
\toprule
Views & LPIPS & PSNR & SSIM & \cdl{} & \fscore{0.01} \\
\midrule
$1$       & 0.0932 & 21.02 & 0.922 & 0.0223 & 0.597 \\
$2$       & 0.0698 & 23.20 & 0.932 & 0.0131 & 0.745 \\
$4$       & 0.0553 & 24.71 & 0.939 & 0.0080 & 0.845 \\
$8$       & 0.0494 & 25.65 & 0.943 & 0.0067 & 0.889 \\
\bottomrule
\end{NiceTabular}
\end{minipage}
\hfill
\begin{minipage}[t]{0.51\textwidth}
\centering
\caption{\textbf{Source of the geometry seed.}
Geometry seeds from ground-truth depth versus VGGT-predicted point maps on OmniObject3D with four input views.
LPIPS and CD-L1 are lower-is-better; PSNR, SSIM, and F-score are higher-is-better.}
\label{tab:vggt}

\vspace{2pt}
\setlength{\tabcolsep}{2pt}
\begin{NiceTabular}{@{}lccccc@{}}
\toprule
Seed & LPIPS & PSNR & SSIM & \cdl{} & \fscore{0.01} \\
\midrule
w/ Depth & 0.1628 & 18.25 & 0.873 & 0.0136 & 0.723 \\
w/ VGGT  & 0.1696 & 18.14 & 0.871 & 0.0258 & 0.414 \\
\bottomrule
\end{NiceTabular}
\end{minipage}

\end{table*}

%% file: sections/6_conclusion.tex
\section{Conclusion}
\label{sec:conclusion}
We presented \ours{}, a framework for generating 3D meshes that remain faithful to observed geometry and appearance. Its central insight is that observations can directly initialize a generator's latent state, giving the generative prior a starting point grounded in the object being reconstructed. Latent forcing improves geometric fidelity even without additional training, and fine-tuning both flows further improves appearance as well as gains in geometry. Across our evaluations, these gains extend to additional input views and downstream 6D pose estimation. We also introduced FORGE3DBench to evaluate observation fidelity under realistic scene context, lighting variation, and occlusion. A limitation is that the seed is inserted only once at initialization, so latent forcing encourages but may not fully preserve observed details during denoising. In addition, appearance is encoded as patch-level features, which may not capture fine pixel-level details. Together, our method and benchmark advance 3D generation toward reconstructing the particular object observed.

%% file: sections/8_appendix.tex
\section{FORGE3DBench Examples}
\label{sec:app:bench_montage}
\cref{fig:bench_montage} shows example scenes from FORGE3DBench.
The rows cover two environments, a factory and a park, each with three layouts: objects on the ground, objects on a table, and a table with the GR-1 robot, where tiles marked ``Grasp'' show the robot grasping the target object.
The inset in each tile shows the target object cropped with its modal mask, so regions hidden by other objects or by the robot hand are missing.
The examples span cluttered arrangements, varied floor and table materials, and illumination ranging from dim scenes to strong sunlight with hard shadows, which together determine how much of each target is observed.

\input{figures/fig_bench_montage}

\section{Single-view Results}
\label{sec:app:singleview}
\input{figures/fig_qualitative}

We evaluate the single-view setting on the same $300$ Toys4K objects as \cref{tab:main}, where every method receives only the front view of each object, and compute the metrics as in \cref{tab:main}.
\ours{} uses the same model as in the multi-view experiments: latent forcing encodes the observations of the front view alone, and the \slat{} flow is conditioned on this anchor view without auxiliary-view tokens.
Since $35\%$ of the training samples use a single-view seed (\cref{sec:exp:setup}), this setting requires no separate model.

\cref{tab:singleview} shows that \ours{} achieves the best score on every metric.
Compared with CUPID, the strongest baseline in this setting, it reduces LPIPS by $19\%$ ($0.1154\rightarrow0.0932$), improves PSNR by $1.43$\,dB ($19.59\rightarrow21.02$), and raises F-score from $0.445$ to $0.597$.
The margin in Chamfer-L1 is smaller ($0.0237\rightarrow0.0223$), likely because a single view leaves most of the object unobserved, so the completed shape depends more on the generative prior.
Notably, the single-view F-score of \ours{} already exceeds those of four of the five baselines that receive four views in \cref{tab:main}.
These results show that the benefits of \ours{} extend to single-view mesh generation, even without complementary views.

\input{tables/tab_singleview}

\begin{newtext}
\section{Implementation Details}
\label{sec:app:impl}
\input{figures/fig_attention_impl}

\paragraph{Appearance latent forcing.}
We start from the active voxels $\actives$ generated by the sparse-structure flow in the first stage, and split them into voxels seen in at least one input view, $\vis$, and unseen voxels, $\invis$ (\cref{fig:attention_impl}a).
In \slat{} generation, each active voxel corresponds to one latent token.
For each seen voxel, we average the DINOv2 patch features at its projections in the views that observe it, which yields the single feature per voxel expected by the pretrained \slat{} encoder; unseen voxels receive Gaussian noise (\cref{fig:attention_impl}b).
The \slat{} encoder maps this voxel input to $\mathbf{z}_{\mathrm{SLAT}}$, which initializes the \slat{} flow (\cref{eq:appearance_seed}).
Averaging is used only for this initialization: during generation, each token attends to all of its corresponding patches in every view through the cross-attention below.

\paragraph{Correspondence-aware multi-view attention.}
We assign a correspondence bias only to the cross-attention between voxel tokens and image tokens.
The self-attention among voxel tokens is left unchanged, so unseen voxels still receive information from the other voxel tokens, including the seen ones.
Every voxel token uses full attention on the anchor view and biased attention on the auxiliary views (\cref{fig:attention_impl}c).
A seen voxel is assigned zero bias on the patches around its projection in each auxiliary view and $-10$ elsewhere, so that it attends to its corresponding patches across all views.
An unseen voxel does not correspond to any image patch and is assigned $-10$ on every auxiliary-view patch.
Since the bias depends only on the voxels and the cameras, it is computed once per sample and reused across all layers and sampling steps.

\section{Further Analysis}
\label{sec:app:further}
\input{figures/fig_failure_cases}

\paragraph{Transfer of forced observation latents.}
\cref{fig:failure_cases} presents success and failure cases of \ours{}, pairing each input view with the output rendered from the same viewpoint.
\ours{} faithfully transfers observed appearance, including lighting and texture, while fine details such as printed text and logos may not be fully preserved.
We attribute this partly to the spatial granularity of patch-level image features, which capture broader appearance cues but may not retain all details needed to reproduce intricate patterns.
\end{newtext}

%% file: figures/fig_bench_montage.tex
\begin{figure}[t]
  \centering
  \setlength{\abovecaptionskip}{2pt}
  \includegraphics[width=\linewidth]{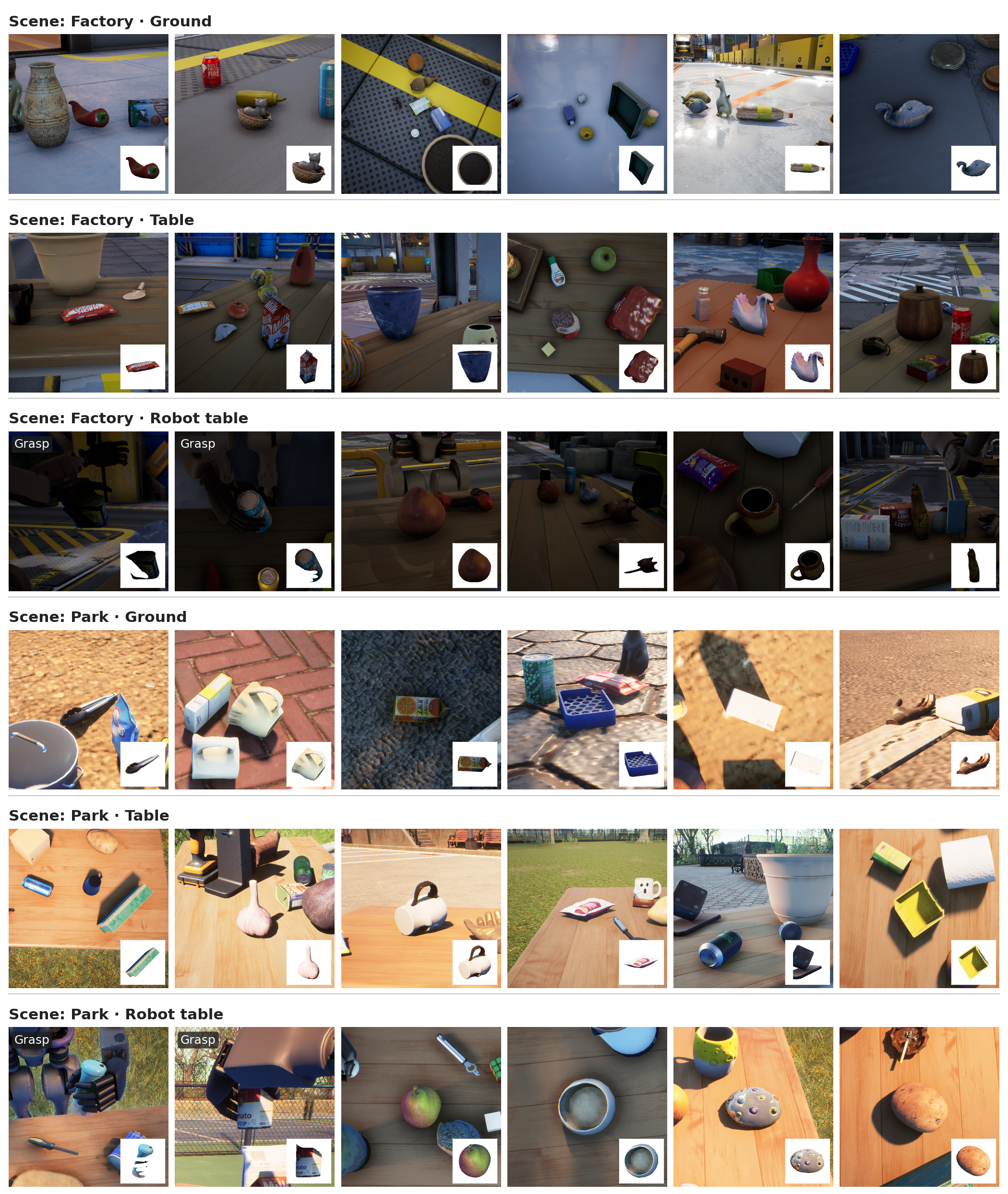}
  \input{figures/fig_bench_montage_caption.tex}
  \label{fig:bench_montage}
\end{figure}

%% file: figures/fig_bench_montage_caption.tex
\caption{\textbf{Example scenes from FORGE3DBench.}}

%% file: figures/fig_qualitative.tex
\begin{figure}[t]
  \centering
  \setlength{\abovecaptionskip}{2pt}
  \includegraphics[width=\linewidth]{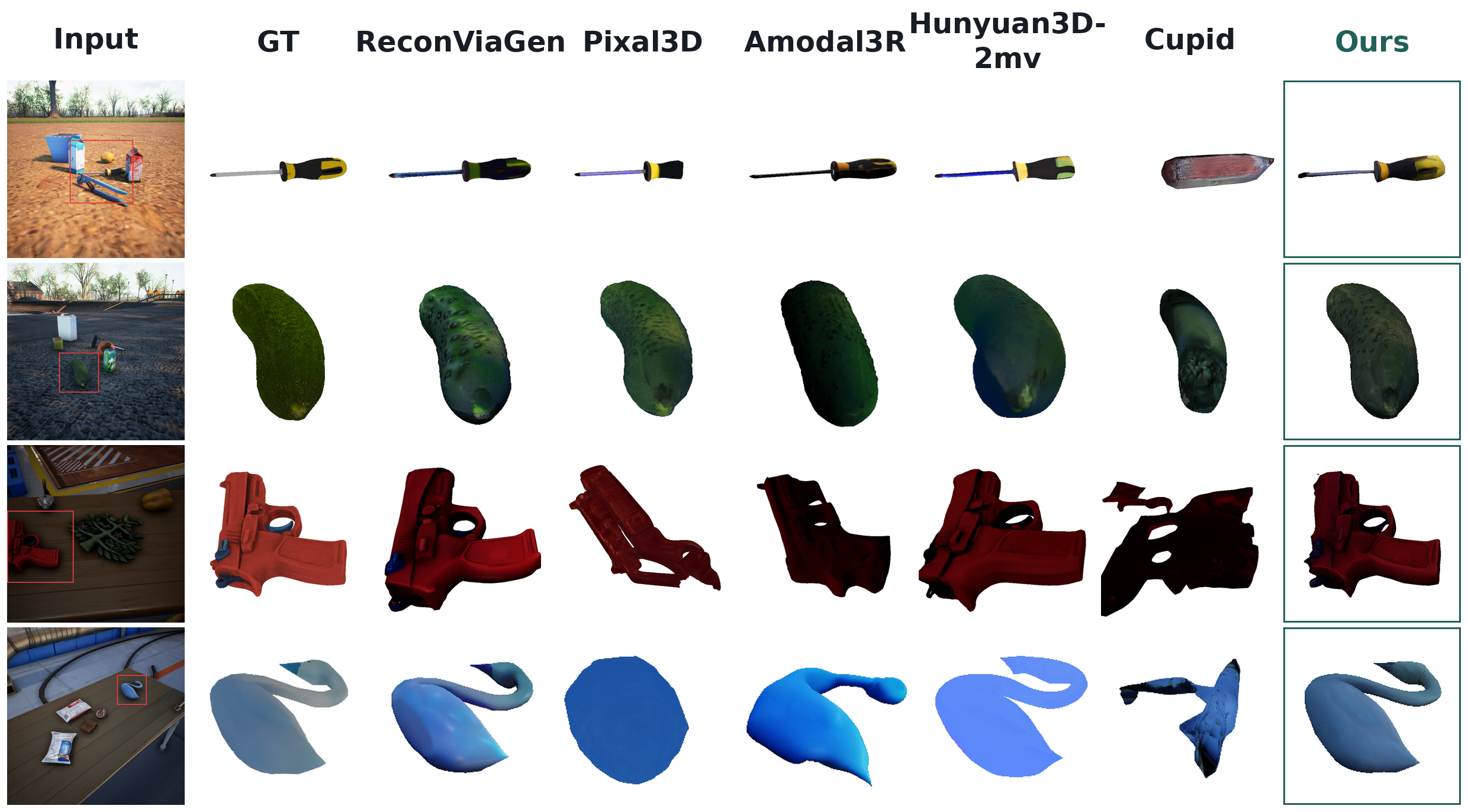}
  \input{figures/fig_qualitative_caption.tex}
  \label{fig:qualitative}
\end{figure}

%% file: figures/fig_qualitative_caption.tex
\caption{\textbf{Qualitative comparison on FORGE3DBench (multi-view input).}
Input shows the anchor view given to each method, with the target object boxed in red; GT is the ground-truth rendering used for evaluation. Zoom in for details.}

%% file: tables/tab_singleview.tex
\begin{table}[ht]
    \centering
    \caption{\textbf{Single-view mesh reconstruction results on Toys4K.}
    We denote \bestbox{best} and \secondbox{second best} values in each column.
    Every method receives only the front view of each object.
    Appearance is evaluated at the input view and at novel views, and geometry using
    Chamfer-L1 (CD-L1) and F-score at a threshold of $0.01$ in unit-cube coordinates.
    $\downarrow$/$\uparrow$ indicates lower/higher is better.}
    \label{tab:singleview}
    \setlength{\tabcolsep}{2.2pt}
    \begin{NiceTabular}{@{}lccccc@{}}
    \toprule
     & \multicolumn{3}{c}{Appearance} & \multicolumn{2}{c}{Geometry} \\
    \cmidrule(lr){2-4}\cmidrule(lr){5-6}
    Method & LPIPS \mdown & PSNR \mup & SSIM \mup & \cdl{} \mdown & \fscore{0.01} \mup \\
    \midrule
    \methodcite{chang2025reconviagen} & 0.1259 & 18.68 & 0.902 & 0.0270 & 0.375 \\
    \methodcite{li2026pixal3d} & 0.1321 & 19.07 & 0.907 & 0.0444 & 0.327 \\
    \methodcite{wu2025amodal3r} & 0.1384 & 17.68 & 0.892 & 0.0289 & 0.350 \\
    \methodcite{zhao2025hunyuan3d2} & 0.1175 & 19.57 & 0.907 & 0.0245 & 0.435 \\
    \methodcite{cupid2025} & \secondcell{0.1154} & \secondcell{19.59} & \secondcell{0.910} & \secondcell{0.0237} & \secondcell{0.445} \\
    \Ours & \bestcell{0.0932} & \bestcell{21.02} & \bestcell{0.922} & \bestcell{0.0223} & \bestcell{0.597} \\
    \bottomrule
    \end{NiceTabular}
  \end{table}

%% file: figures/fig_attention_impl.tex
\begin{figure}[t]
  \centering
  \setlength{\abovecaptionskip}{2pt}
  \includegraphics[width=\linewidth]{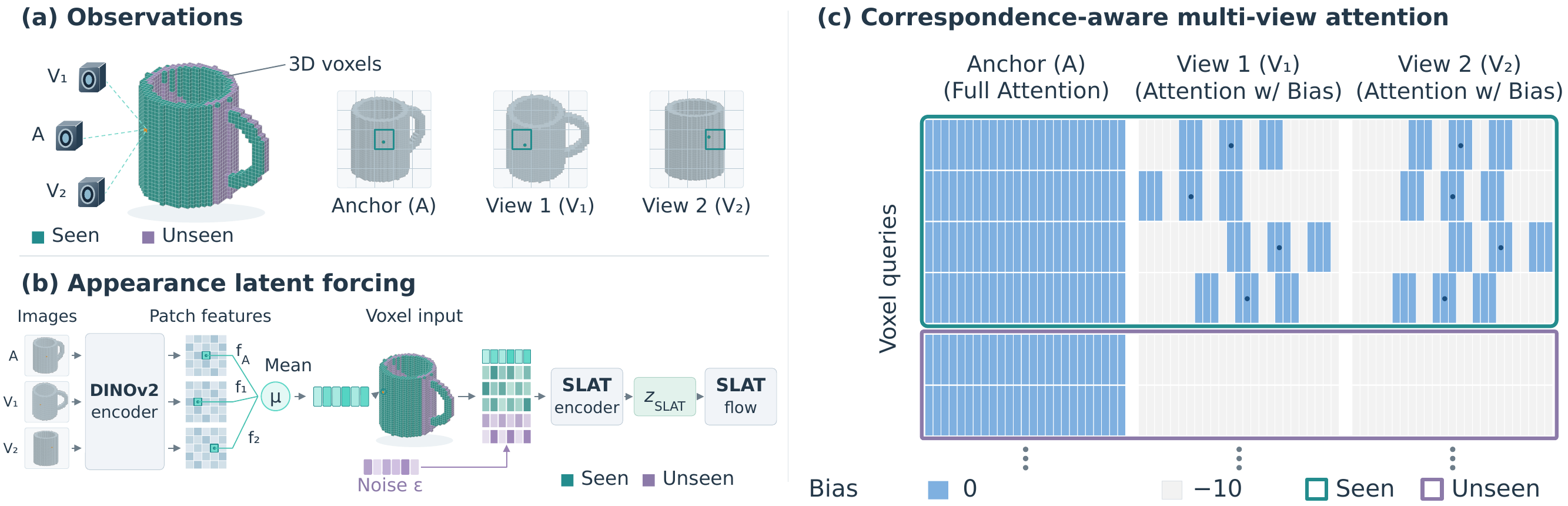}
  \caption{\color{revcolor}\textbf{Appearance latent forcing and correspondence-aware multi-view attention.}
  \textbf{(a)} Active voxels generated by the sparse-structure flow, marked as seen if visible in at least one input view and unseen otherwise.
  \textbf{(b)} Image features of the views observing each seen voxel are averaged, unseen voxels receive noise, and the \slat{} encoder maps the voxel input to $\mathbf{z}_{\mathrm{SLAT}}$, which initializes the \slat{} flow.
  \textbf{(c)} Cross-attention bias: all voxel queries use full attention on the anchor view and biased attention on the auxiliary views, where seen queries attend to the patches around their projections and unseen queries receive $-10$ on every patch.}
  \label{fig:attention_impl}
\end{figure}

%% file: figures/fig_failure_cases.tex
\begin{figure}[t]
  \centering
  \setlength{\abovecaptionskip}{2pt}
  \includegraphics[width=0.65\linewidth]{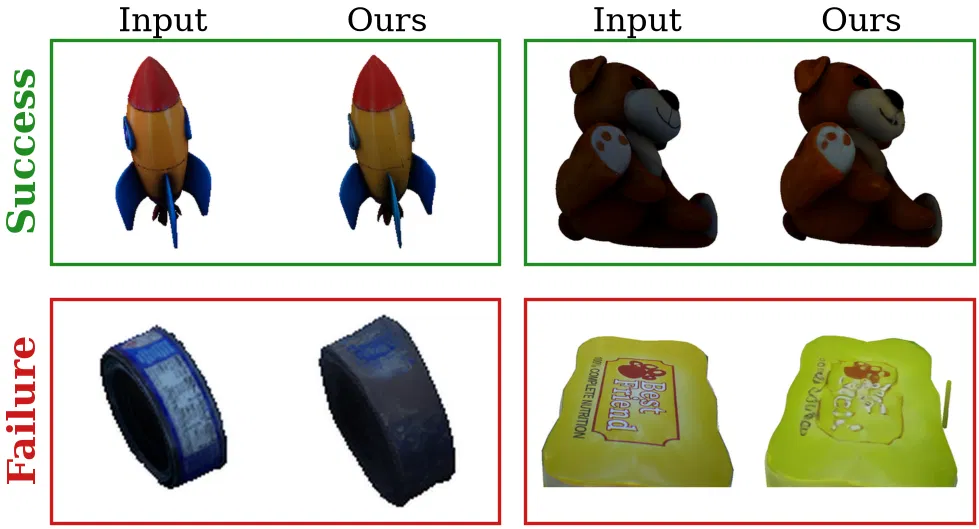}
  \caption{\color{revcolor}\textbf{Success and failure cases of latent forcing.}
  Each panel shows an input view and the output of \ours{} rendered from the same viewpoint.
  Top: object-specific appearance and lighting are transferred to the output.
  Bottom: fine-grained printed text and logos are lost.}
  \label{fig:failure_cases}
\end{figure}